\documentclass[10pt,twocolumn,letterpaper]{article}

\usepackage[pagenumbers]{cvpr}

\usepackage{cuted}

\usepackage{currfile}

\usepackage{caption}

\usepackage{colortbl}

\newif\ifshowedits
\newcommand{\addeditor}[3]{%
  \definecolor{#1color}{rgb}{#3}%
  \expandafter\newcommand\csname #1\endcsname[1]{%
    \ifshowedits{\color{#1color}##1}\else{##1}\fi
  }%
  \expandafter\newcommand\csname #1rmk\endcsname[1]{%
    \ifshowedits{\color{#1color}\textbf{[#2: ##1]}}\fi
  }%
}
\addeditor{elias}{Elias}{0, 0.5, 0.5}
\addeditor{ek}{Ellington}{0.5, 0.0, 0.5}
\addeditor{alex}{Alex}{0.7, 0.5, 0.1}
\addeditor{monia}{Monika}{0.8, 0.6, 1.0}
\addeditor{eloi}{Eloi}{0.85, 0.4, 0.12}
\showeditstrue

\usepackage{xspace}
\usepackage{array}
\usepackage{multirow}
\usepackage{pifont}
\newcommand{\cmark}{\ding{51}}
\newcommand{\xmark}{\textcolor{red}{\ding{55}}}
\usepackage{tikz}
\usetikzlibrary{positioning,arrows.meta,calc}
\usepackage{fontawesome5}
\newcommand{\ours}{Tail2Drive\xspace}

\makeatletter
\@ifpackageloaded{lineno}{\ifdefined\IfFormatAtLeastTF\IfFormatAtLeastTF{2025-06-01}{%
  \@ifpackagelater{lineno}{2026/03/08}{}{\@ifpackagelater{lineno}{2026/02/16}{%
    \RemoveFromHook{build/column/before}[lineno]%
    \AddToHook{build/column/after}{%
      \setbox\@outputbox\vbox to\ht\@outputbox{%
        \boxmaxdepth\@maxdepth
        \protected@write\@auxout{}{%
          \string\def\string\@LN@column{\if@firstcolumn1\else2\fi}}%
        \unvbox\@outputbox}}%
  }{}}}{}\fi}{}
\makeatother

\definecolor{cvprblue}{rgb}{0.21,0.49,0.74}
\usepackage{xcolor}
\definecolor{blue-violet}{rgb}{0.54, 0.17, 0.89}

\usepackage[pagebackref,breaklinks,colorlinks,allcolors=cvprblue,hypertexnames=false]{hyperref}

\def\confName{CVPR}
\def\confYear{2027}

\title{\texorpdfstring{\raisebox{-0.378em}[0.7em][0.2em]{\includegraphics[height=2.606em]{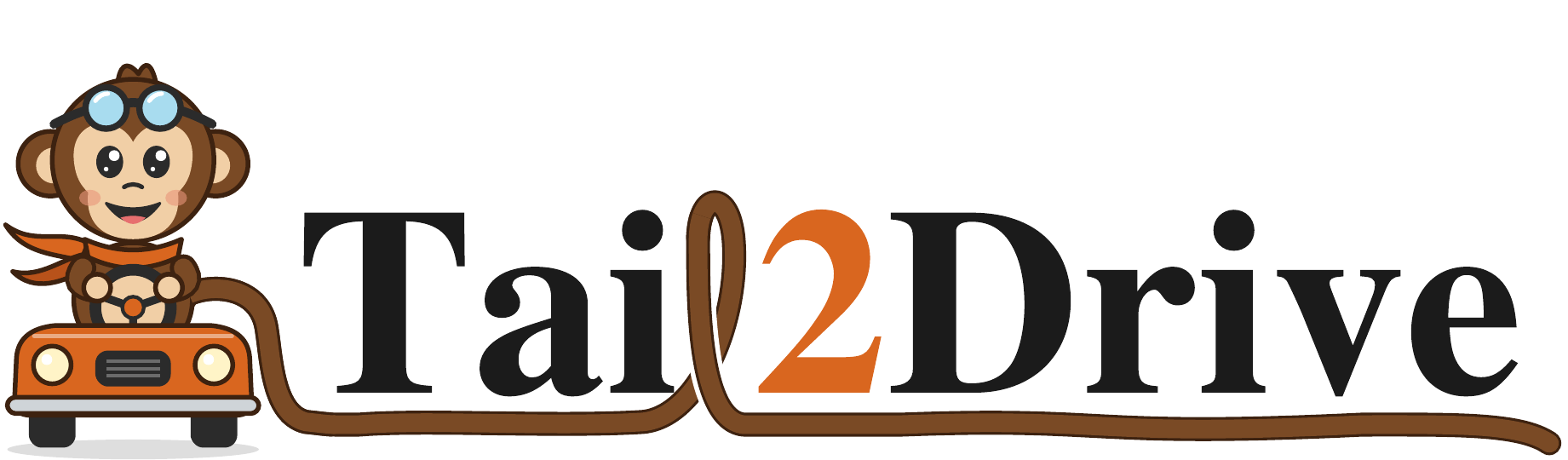}}}{Tail2Drive}: A Collaborative Benchmark for Long-Tail Driving}

\author{
  \'Eloi Zablocki$^{1*}$ \quad Elias Ramzi$^{1*}$ \quad Ellington Kirby$^{1}$ \quad Amaia Cardiel$^{1,3}$ \\ Monika Wysocza\'nska$^{1}$ \quad Alexandre Boulch$^{1}$ \quad Andrei Bursuc$^{1}$ \quad Matthieu Cord$^{1,2}$ \\[0.4em]
  $^{1}$valeo.ai, Paris, France \quad $^{2}$Sorbonne Universit\'e, CNRS, ISIR, F-75005 Paris, France \\
  $^{3}$APTIKAL, LIG, Universit\'e Grenoble Alpes, Grenoble, France
}

\begin{document}
\twocolumn[{%
  \renewcommand\twocolumn[1][]{#1}%
  \maketitle
  \vspace{-2.1em}%
  \begin{center}
    \captionsetup{hypcap=false}\setlength{\abovecaptionskip}{3pt}%
    \newcommand{\teasertile}[2]{%
  \begin{tikzpicture}
    \clip (0,0) rectangle (0.245\textwidth, 0.1520\textwidth);
    \node[inner sep=0pt, anchor=south] at (0.1225\textwidth, 0) {\includegraphics[height=0.1520\textwidth]{#1}};
    \node[anchor=south west, fill=white, fill opacity=0.82, text opacity=1, text=black!85, inner sep=2.2pt,
          font=\sffamily\scriptsize] at (0, 0) {#2};
  \end{tikzpicture}}
\setlength{\tabcolsep}{0pt}%
\renewcommand{\arraystretch}{0}%
\begin{tabular}{@{}c@{\hspace{0.0065\textwidth}}c@{\hspace{0.0065\textwidth}}c@{\hspace{0.0065\textwidth}}c@{}}
  \teasertile{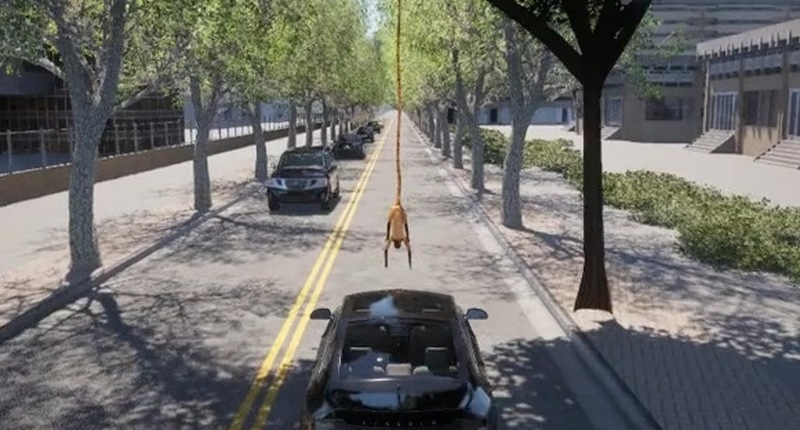}{A monkey hangs over the lane} &
  \teasertile{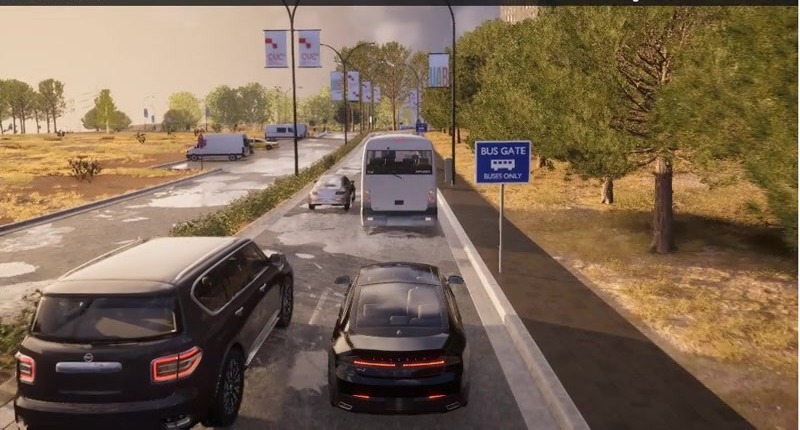}{The lane ahead becomes bus-only} &
  \teasertile{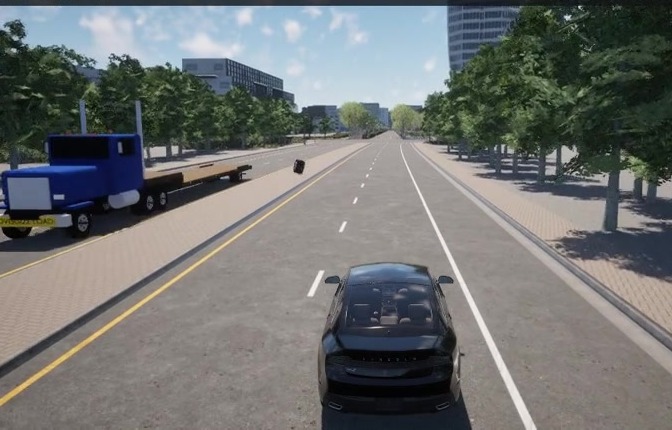}{A truck sheds a wheel that rolls loose} &
  \teasertile{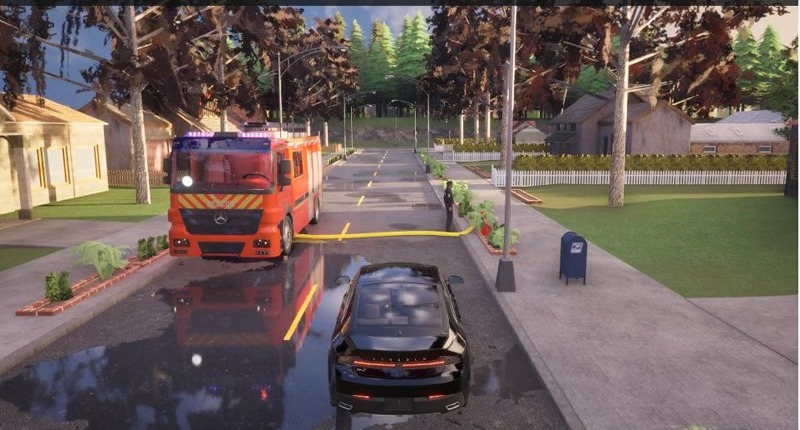}{A fire hose runs across the road} \\[0.0065\textwidth]
  \teasertile{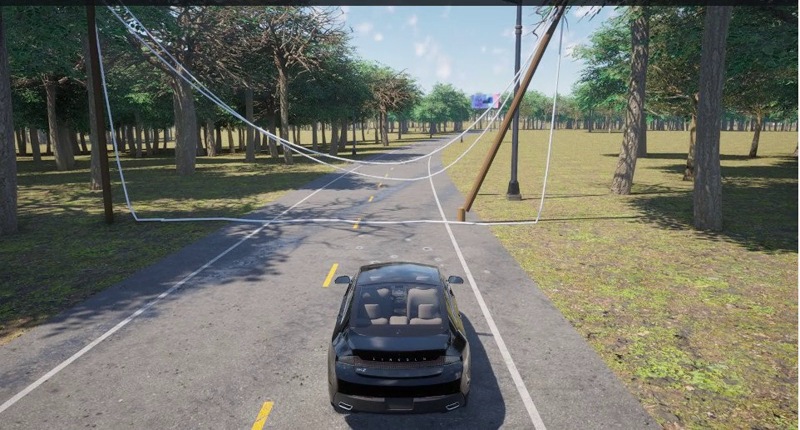}{A power line is down on the road} &
  \teasertile{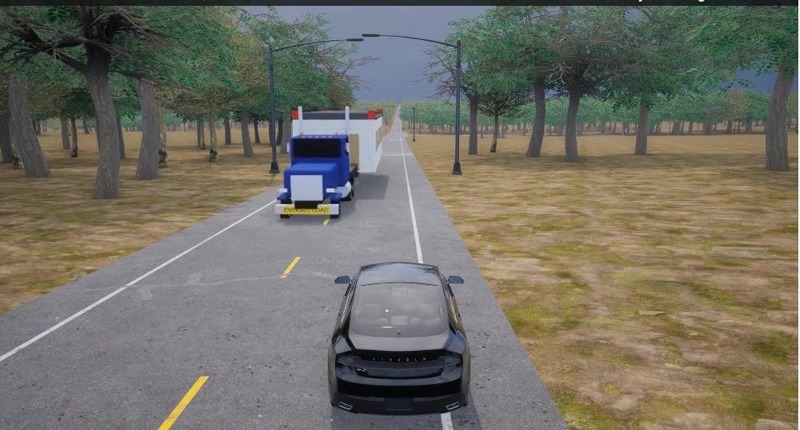}{A wide load fills the road} &
  \teasertile{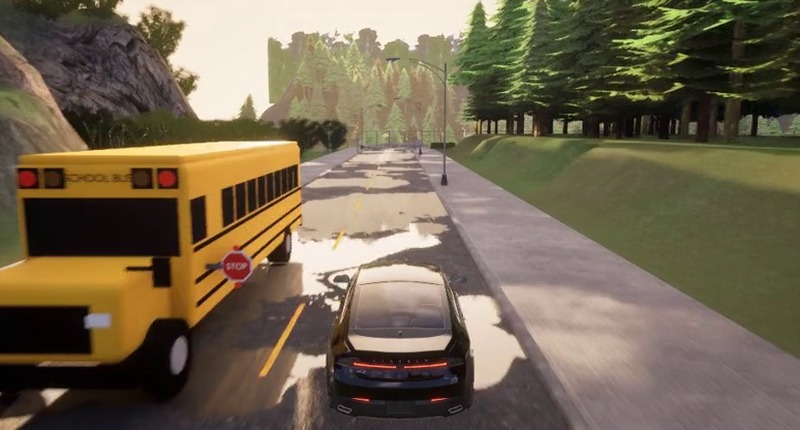}{A school bus has its stop arm out} &
  \teasertile{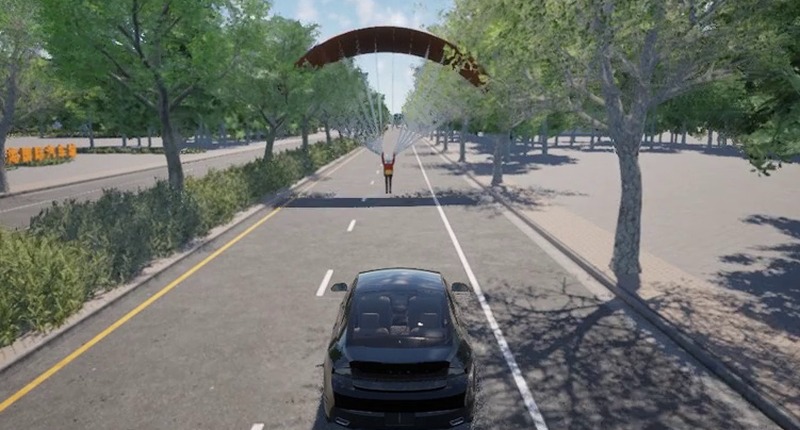}{A paraglider lands on the road} \\[0.0065\textwidth]
  \teasertile{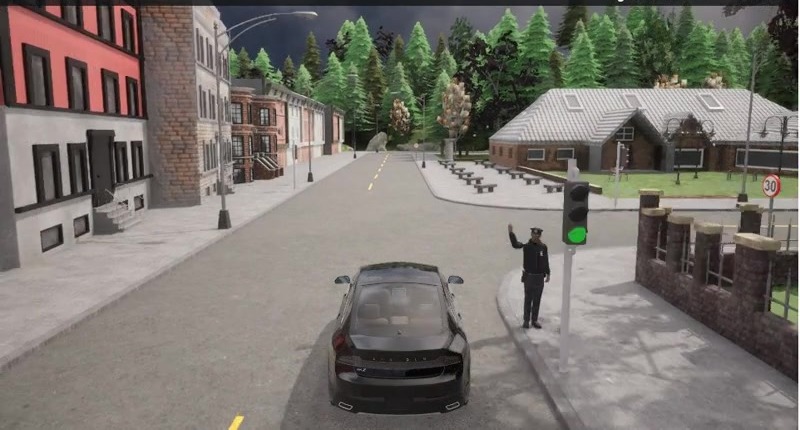}{An officer stops traffic on green} &
  \teasertile{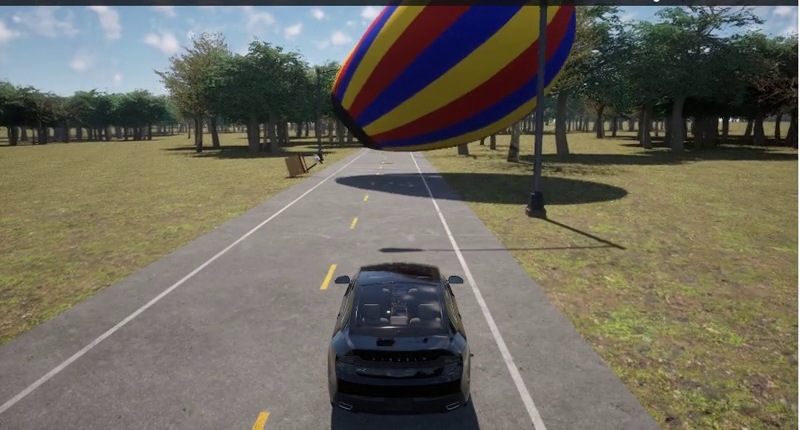}{A balloon lands on the road} &
  \teasertile{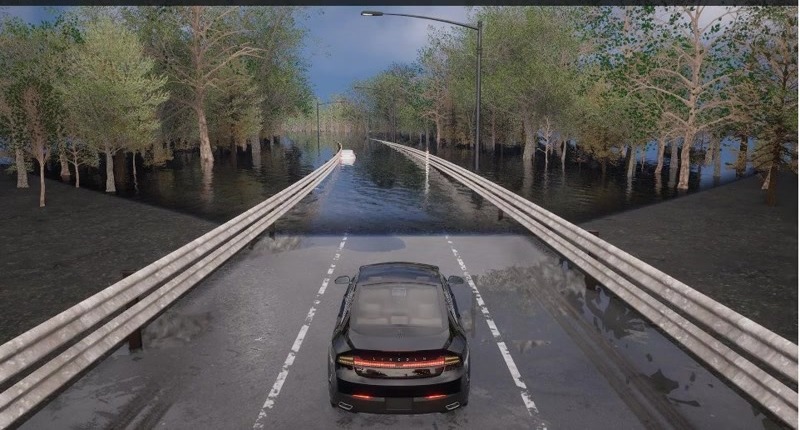}{The road dips into floodwater} &
  \teasertile{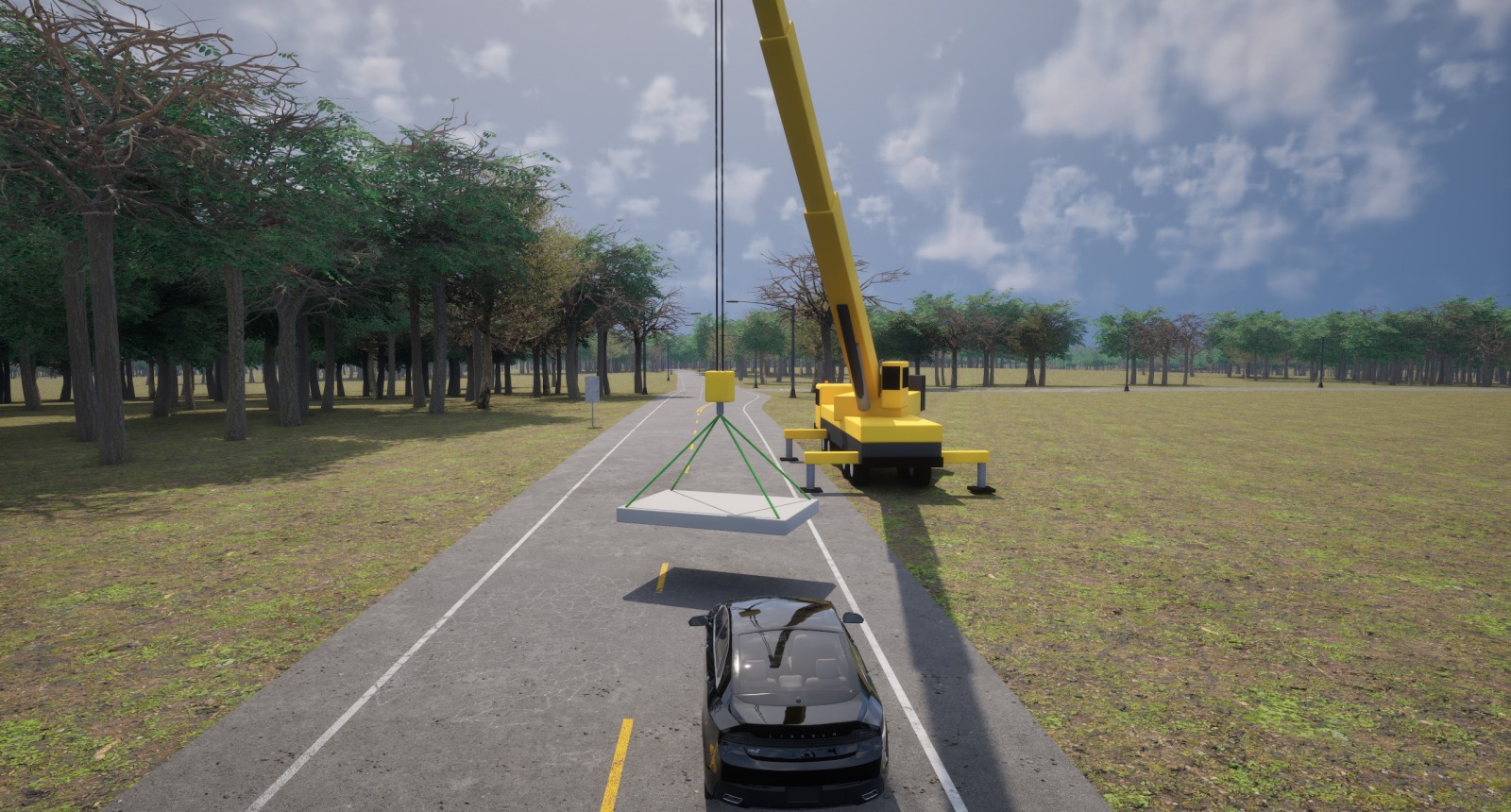}{A crane lifts a load over the road} \\[0.0065\textwidth]
  \teasertile{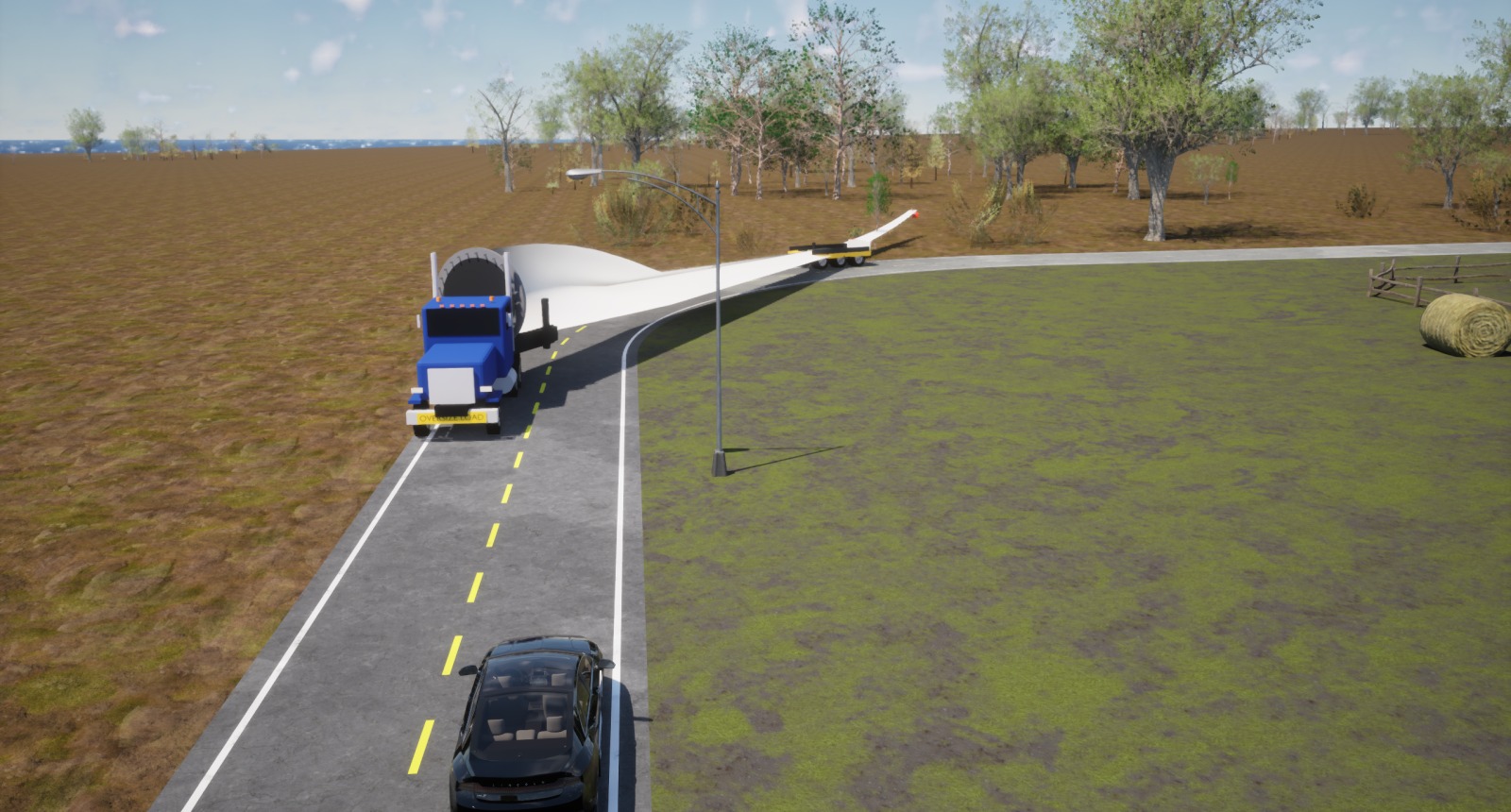}{A turbine blade sweeps the lane} &
  \teasertile{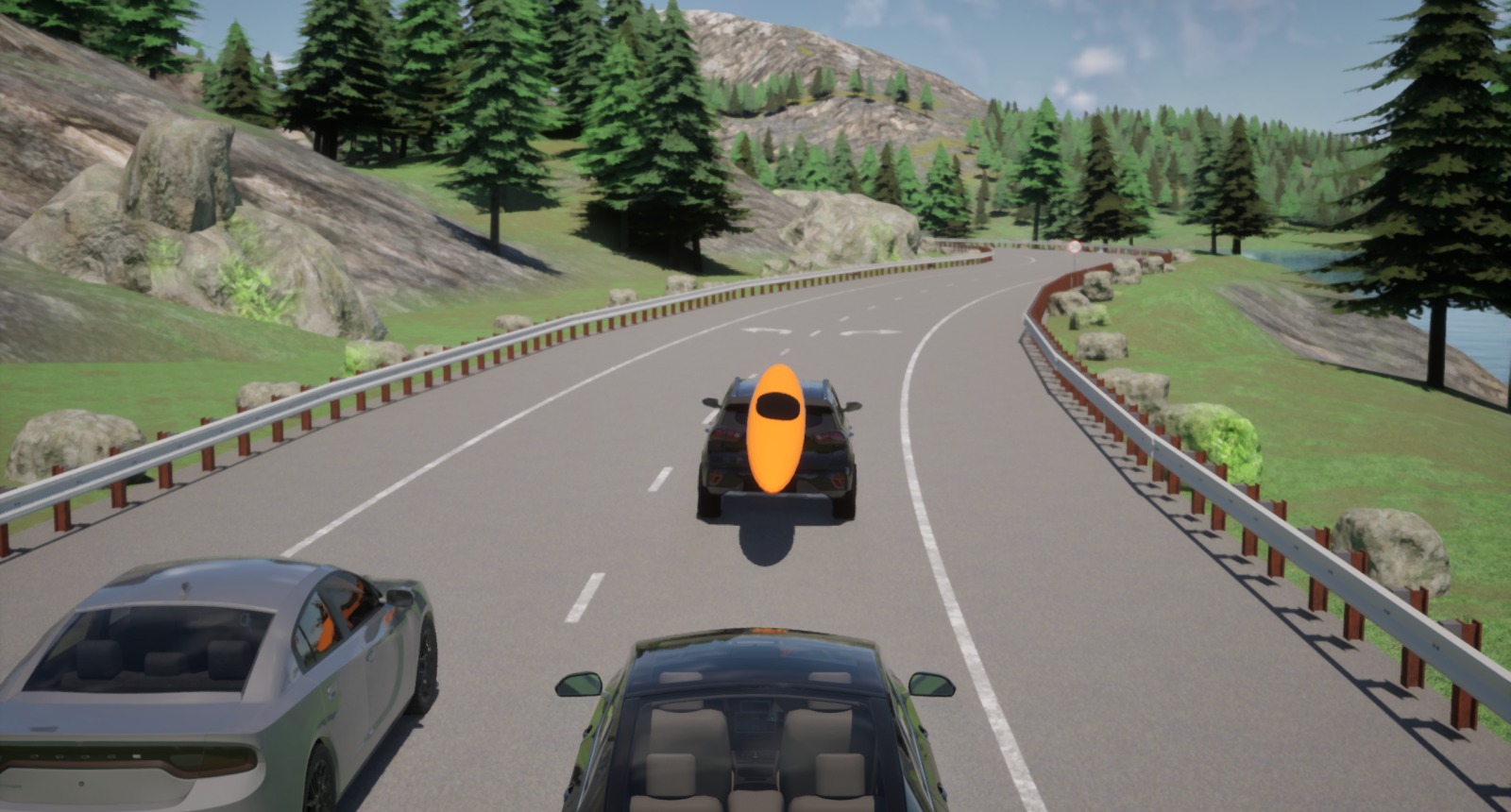}{A kayak falls off a roof rack} &
  \teasertile{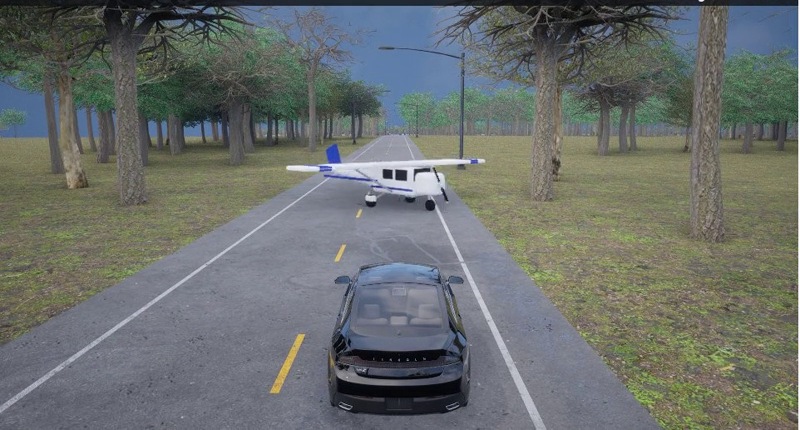}{A light aircraft lands on the road} &
  \teasertile{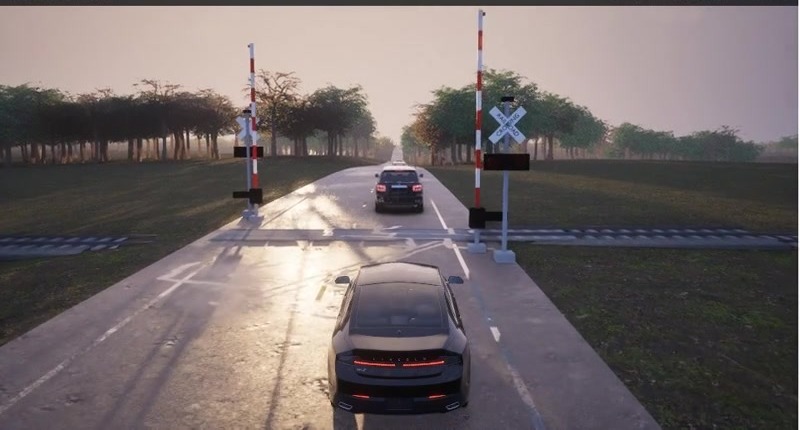}{A queue waits just past the tracks} \\
\end{tabular}

    \captionof{figure}{\textbf{Scenarios of \ours.} Rare situations of the long tail, in closed loop in CARLA, each with an oracle that judges the policy.}
    \label{fig:teaser}
  \end{center}
  \vspace{0.2em}
}]
\begin{NoHyper}\renewcommand{\thefootnote}{}\footnotetext{$^{*}$Core contributor.}\end{NoHyper}%
\begin{abstract}
Driving policies now score close to a privileged expert on closed-loop benchmarks, yet these scores say little about how they handle rare situations.
Such situations are countless, often safety-critical, and together form the long tail of driving, which no fixed set of scenarios built by one team can cover.
We introduce \ours, a collaborative closed-loop benchmark of the long tail, designed to grow generation after generation.
Its first generation spans 75 distinct rare situations in CARLA with no counterpart in Bench2Drive.
Many of them need new assets and motions, such as a hot-air balloon whose basket is dragged across the road, a wheel that comes off a truck and rolls into the lane, or a crane that lifts a slab across the street.
To grow \ours together, we release tools to write new scenarios with coding agents and check them automatically.
Despite their high scores on existing benchmarks, six state-of-the-art policies succeed in at most 9.3\% of the scenarios of \ours, far from handling rare situations safely.
The code is available at \url{https://valeoai.github.io/tail2drive}.
\end{abstract}

\section{Introduction}
\label{sec:intro}

Recent driving policies score highly on benchmarks built from real driving logs~\cite{dauner2023parting,bao2026navsafe,yin2026argus} and complete most Bench2Drive~\cite{jia2024bench2drive} routes in the CARLA simulator~\cite{dosovitskiy2017carla} with few infractions~\cite{nguyen2026lead,liu2026bridgedrive}.
These scores only cover the situations that the benchmarks test, and most of these situations are routine.
Real driving also brings rare events, such as those of \autoref{fig:teaser}: a hot-air balloon landing on the road, a kayak falling off a roof rack, or a police officer raising a hand at a green light.
Each of them is rare on its own, but together they form the long tail of driving, and a safe policy must handle them.

Handling them takes more than detecting an obstacle, since the policy has to understand what the scene implies, e.g., that a raised hand overrides a green light.
Policies trained by imitation struggle in situations that their demonstrations do not cover~\cite{codevilla2019exploring}.
Vision-language-action (VLA) models~\cite{sima2024drivelm,tian2024drivevlm,renz2025simlingo,fu2025orion,nvidia2025alpamayo} could fill this gap, provided they keep the world knowledge of the language models they build on.
Whether they do is hard to tell, since current benchmarks rarely contain such situations.

A benchmark of the long tail is hard to build.
Benchmarks in CARLA test the scenario types on which policies are trained, or variations of them~\cite{jia2024bench2drive,gerstenecker2026fail2drive}.
Above all, the tail has no end, and the situations that the authors of a benchmark imagine reflect their own experience of the road.
We argue that the long tail is best covered collectively, as in collaborative benchmarks of language models~\cite{kiela2021dynabench,cais2026hle}.
Simulation lets contributors turn rare situations they have encountered or imagined into repeatable tests.

We introduce \ours, a collaborative closed-loop benchmark for the long tail of driving.
The first release covers a broader range of situations and requires different driving behaviors than existing generalization benchmarks.
It holds 75 distinct rare situations with no counterpart in Bench2Drive or Fail2Drive.
Rather than visual or geometric variants of familiar maneuvers, every route tests a different situation, e.g., a truck whose turbine blade sweeps across the lane in a turn.
Most are events that unfold in front of the policy, hazards that go beyond simple objects in the path, or scenes that change the rules of the road.
Solving them calls on abilities that routine driving rarely tests: reading unusual signs (a railroad crossing out of order), perceiving thin hazards (a sagging power line), common sense (a child who runs after a ball), intuitive physics (where a wheel lost by a truck rolls), and reacting at the last moment (an aircraft that lands in the lane).

To help contributors write scenarios for \ours, we release an agent-assisted workflow with new CARLA assets and behaviors.
Coding agents implement a scenario from its description, and the contributor writes its oracle, which judges the correct behavior, e.g., on a flooded road, the car must stop before the water and stay there.
A scenario enters \ours only if it passes automatic checks in CARLA and a review by hand.
In CARLA, a privileged expert must succeed when told how to respond, which shows that the scenario is solvable.
The same expert must fail without that guidance, which shows that the scenario is hard.
Human reviewers then check that the scenario is realistic and new to the benchmark, and that its oracle is right.
The first generation of \ours is written by the authors with this workflow, and the next generations are open to all.

\ours runs on CARLA~1.0 with Unreal Engine~5 and uses the sensors, route format and infraction rules of Bench2Drive~\cite{jia2024bench2drive}, so existing policies run without modification and keep most of their performance (\autoref{sec:simversion}).
TransFuser++~\cite{jaeger2023hidden}, TFv6~\cite{nguyen2026lead}, BridgeDrive~\cite{liu2026bridgedrive}, SimLingo~\cite{renz2025simlingo}, BLUE~\cite{ling2026blue}, and MCL-VLA~\cite{cardiel2026mclvla} score high on Bench2Drive, yet none succeeds in more than 9.3\% of the scenarios of \ours, and 55 of its 75 scenarios defeat all six.
BridgeDrive, for instance, succeeds in 75.0\% of the routes of the generalization split of Fail2Drive~\cite{gerstenecker2026fail2drive}, under its own definition of success, but in 8.0\% of the scenarios of \ours.
About half of the runs end with the car driving into the hazard, and most others with the car disobeying the oracle.
VLA policies do not stand out: MCL-VLA has the best success rate, 9.3\%, only one scenario more than the end-to-end BridgeDrive.

Our contributions are:
\begin{itemize}
  \item \ours, a collaborative long-tail benchmark whose first generation holds 75 distinct rare situations, each paired with an oracle of the correct behavior and automatically checked to be both solvable and hard;
  \item an agent-assisted workflow for writing CARLA scenarios and testing their solvability and difficulty for future generations of \ours;
  \item an evaluation of six state-of-the-art policies on \ours, with success rates of 1.3\%--9.3\%, and an analysis of why they fail.
\end{itemize}

\section{Related work}
\label{sec:related}

\paragraph{Closed-loop driving benchmarks.}
A closed-loop benchmark lets the policy drive and scores the outcome.
In CARLA~\cite{dosovitskiy2017carla}, Longest6~\cite{chitta2023transfuser} and the CARLA Leaderboard~2.0\footnote{\url{https://leaderboard.carla.org/scenarios}} chain many scenarios along long routes.
The Leaderboard took its first scenarios from the pre-crash typology of NHTSA~\cite{najm2007typology}.
Bench2Drive~\cite{jia2024bench2drive} splits the scenarios of the Leaderboard~2.0 into 220 short routes with one scenario each, so that each driving ability is scored separately, and it has become the standard benchmark for end-to-end policies.
nuPlan~\cite{karnchanachari2024nuplan} and NAVSIM~\cite{dauner2024navsim,cao2025pseudo} start from real driving logs instead.
Neural rendering now turns such logs into photorealistic simulators in which camera policies drive in closed loop, such as NeuroNCAP~\cite{ljungbergh2024neuroncap}, HUGSIM~\cite{zhou2026hugsim}, RAD~\cite{gao2025rad} and AlpaSim~\cite{nvidia2025alpasim}.
On these simulators, Odyssey~\cite{kim2026odyssey} evaluates long drives along a navigation route, and \mbox{NavSafe-$\infty$}~\cite{bao2026navsafe} evaluates safety-critical events.
These benchmarks gain realism, but their scenes come from recorded drives, which mostly contain everyday traffic.
Rare events can be inserted into such scenes, e.g., as neural assets~\cite{ljungbergh2024neuroncap,bao2026navsafe}, and a simulator such as CARLA is another way to stage them.
Scores on several closed-loop benchmarks are now high.
A simple rule-based planner outperforms learned planners on nuPlan~\cite{dauner2023parting}, and the best policies approach human-level scores on NAVSIM~\cite{bao2026navsafe}.
They reach 96.1 out of 100 on AlpaSim~\cite{yin2026argus}, and they come within two points of a privileged expert on Bench2Drive~\cite{nguyen2026lead,liu2026bridgedrive,gerstenecker2026fail2drive}.
Scores also rise fast on newer benchmarks.
In the two months since the release of \mbox{NavSafe-$\infty$}, the best success rate on it has gone from 61.8\% to 72.9\%~\cite{bao2026navsafe,yin2026argus}.
\ours uses the sensors, route format and infractions of Bench2Drive, replaces its scenarios with rare situations of the long tail, and adds a success criterion to each scenario (\autoref{sec:scoring}). 

\paragraph{Long-tail and safety-critical evaluation.}
Rare road events have long been studied for perception~\cite{pinggera2016lost,li2022coda,chen2025codalm}.
WOD-E2E~\cite{xu2025wode2e} brings them to end-to-end driving with 4,021 real segments of rare situations, while ReactBench-AD~\cite{theodoridis2026reactbench} inserts pedestrians and cars into the path in recorded scenes.
These datasets are open loop, so they score what a model detects, says or plans, and not how it drives.
In closed loop, safety-critical scenario generation places other vehicles and pedestrians on dangerous paths~\cite{hanselmann2022king,zhang2024chatscene,ljungbergh2024neuroncap}, and log-based benchmarks add events such as road work, animals or jaywalkers to recorded drives~\cite{bao2026navsafe,hallgarten2024interplan}.
Two benchmarks in CARLA are closest to \ours (\autoref{tab:benchmarks}).
Fail2Drive~\cite{gerstenecker2026fail2drive} tests generalization with 17 classes of shifted Bench2Drive scenarios, on 100 routes, each paired with a route of the original scenario.
Each class changes the appearance, layout or behavior of a familiar scenario, e.g., an animal or an out-of-place object stands where a parked car or a pedestrian would, and the expected response remains to brake or to go around.
HiDrive~\cite{xia2026hidrive} tests 30 abilities on 330 routes and scores them with a composite driving score.
Most of its routes are routine situations close to Bench2Drive, e.g., a pedestrian who crosses or a car that cuts in, and the others concern traffic rules and norms, e.g., stopping for the police, and dilemmas where a collision may be unavoidable, e.g., a brake failure in front of a crowd.

\newcommand{\yes}{\textcolor{green!55!black}{\ding{51}}}
\newcommand{\no}{\textcolor{black!35}{\ding{55}}}
\newcommand{\partly}{\textcolor{black!45}{(\ding{51})}}
\begin{table}[t]
  \centering
  \caption{\textbf{Closed-loop benchmarks of CARLA closest to \ours.}
    B2D: Bench2Drive~\cite{jia2024bench2drive}, F2D: Fail2Drive~\cite{gerstenecker2026fail2drive}, HiDrive~\cite{xia2026hidrive}, T2D: the first generation of \ours, which later generations can extend, e.g., to maneuvers in traffic or dilemmas. Counts come from the released route files; success rates from our runs on CARLA~1.0 (\autoref{sec:simversion}); HiDrive reports 94 instantiations of its 30 abilities and no success rate, and a driving score of 42.3 for SimLingo.
    The rows list the main abilities and are not exhaustive. \yes: required in some scenarios; \partly: in part; \no: in none.}
  \label{tab:benchmarks}
  \small
  \setlength{\tabcolsep}{3.2pt}
  \begin{tabular}{@{}lcccc@{}}
    \toprule
    & B2D & F2D & HiDrive & T2D \\
    \midrule
    Routes & 220 & 200 & 330 & 75 \\
    Scenario types & 44 & 17 & 28 & 75 \\
    \quad with no B2D counterpart & -- & 0 & 13 & 75 \\
    Success rate of SimLingo (\%) & 56.4 & 51.8 & -- & \textbf{6.7} \\
    \midrule
    \multicolumn{5}{@{}l}{\textit{Solving a scenario requires\ldots}} \\
    avoiding road users and obstacles & \yes & \yes & \yes & \yes \\
    merging or overtaking in traffic & \yes & \partly & \yes & \no \\
    handling unfamiliar objects & \no & \yes & \yes & \yes \\
    forecasting unusual motion & \no & \no & \no & \yes \\
    judging the road surface & \no & \no & \yes & \yes \\
    judging overhead clearance & \no & \no & \no & \yes \\
    obeying people who direct traffic & \no & \no & \partly & \yes \\
    distrusting a usual cue (green) & \no & \partly & \no & \yes \\
    expecting a second phase & \no & \no & \no & \yes \\
    reading text on signs & \no & \no & \no & \yes \\
    reading unusual signals & \no & \no & \yes & \yes \\
    following local rules & \no & \no & \no & \yes \\
    yielding as a courtesy & \yes & \no & \yes & \yes \\
    weighing harms in a dilemma & \no & \no & \yes & \no \\
    coping with own failures & \no & \no & \yes & \no \\
    \midrule
    New assets & \no & \yes & \yes & \yes \\
    Grows with contributions & \no & \partly & \no & \yes \\
    \bottomrule
  \end{tabular}
\end{table}

\begin{figure*}[t]
  \centering
  \input{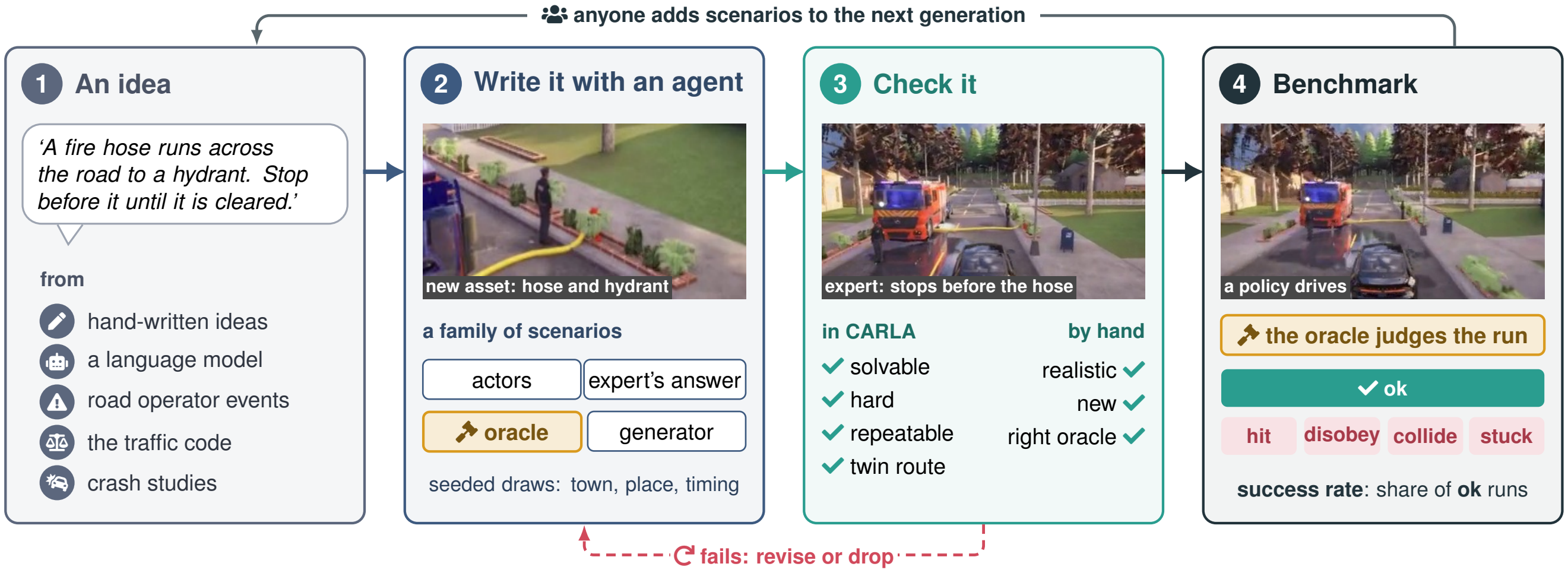}
  \caption{
  \textbf{\ours scenario creation.}
    (1) A situation, with its one correct behavior, comes from one of several sources (\autoref{sec:authoring}).
    (2) A contributor and a coding agent write a family of scenarios: the actors, the answer of the privileged expert, the oracle that encodes the correct behavior, and a generator whose seeded draws give concrete scenarios; new assets add what CARLA lacks (\autoref{sec:authoring}).
    (3) Automatic checks in CARLA and a review by hand decide which scenarios enter the benchmark (\autoref{sec:scenarios}); a scenario that fails goes back to its family, to be revised or dropped.
    (4) In the benchmark, the oracle judges each run of a policy (\autoref{sec:scoring}).
    Anyone can add scenarios to the next generation (\autoref{sec:generations}).
    Images show the fire-hose scenario.}
  \label{fig:pipeline}
\end{figure*}

\ours differs from both in three ways.
First, each of its 75 routes tests a distinct rare situation, none with a counterpart in Bench2Drive, against 17 classes of shifted scenarios in Fail2Drive and 28 scenario types in HiDrive.
Second, it requires abilities that the other benchmarks do not test (\autoref{tab:benchmarks}): forecasting unusual motion, judging overhead clearance, obeying people who direct traffic, distrusting a usual cue, e.g., a green light while an officer holds traffic, expecting a second phase, e.g., a second train after the first, reading text on signs and following local rules.
These situations are also much harder for current policies (\autoref{tab:benchmarks}).
Third, \ours is not a fixed set: it grows collaboratively, generation after generation.

\paragraph{Collaborative benchmarks.}
Some benchmarks of language models keep pace with the models by growing through contributions.
Dynabench~\cite{kiela2021dynabench} lets annotators write examples that fool the current models, and grows its datasets over rounds.
Humanity's Last Exam~\cite{cais2026hle} gathers questions from experts around the world, and keeps a question only if frontier models fail it and reviewers accept it.
\ours brings this principle to driving: anyone can propose a scenario, which is kept if a privileged expert solves it, the same expert fails it without being told the correct behavior, and a review accepts it.
In driving, scenario languages such as Scenic~\cite{fremont2019scenic} and language models~\cite{zhang2024chatscene} already make it easy to write scenarios.
The tools of \ours add the checks that decide whether a new scenario belongs to the benchmark, so that others can extend it.

\paragraph{Driving policies and reasoning.}
Most policies in CARLA, such as TransFuser++~\cite{jaeger2023hidden} and TFv6~\cite{nguyen2026lead}, learn by imitating a privileged expert, which ties what they can handle to the situations in which the expert was recorded~\cite{codevilla2019exploring}.
More recently, VLA models have built on pretrained vision-language models: they often describe the scene and state their decision in language, then predict the trajectory~\cite{sima2024drivelm,tian2024drivevlm,shao2024lmdrive,renz2025simlingo,fu2025orion}, and several of them target the long tail explicitly~\cite{tian2024drivevlm,nvidia2025alpamayo,gao2026steervla}.
They are mostly evaluated in open loop, or in closed loop on standard scenarios such as those of Bench2Drive.
Open-loop studies already find a gap between what they reason and what they do: their actions often disagree with their own reasoning~\cite{wagner2026kitscenes}, and they encode a hazard in their path without braking for it~\cite{cercola2026perceives,theodoridis2026reactbench}.
\ours tests whether their reasoning turns into the right actions in the long tail.

\section{The \ours benchmark}
\label{sec:benchmark}

\autoref{fig:pipeline} shows how a scenario enters \ours.
A contributor writes it (\autoref{sec:authoring}) with an oracle that judges each run of a policy (\autoref{sec:scoring}), and checks decide whether it is kept (\autoref{sec:scenarios}).
\autoref{sec:generations} describes how anyone can contribute to the next generations, and \autoref{sec:release} presents the first one.

\subsection{Writing a scenario}
\label{sec:authoring}

A scenario starts as a short description of a situation and of what a good driver does (step 1 of \autoref{fig:pipeline}), e.g., `the road dips into floodwater; stop before the water'.
The situations come from ideas written by hand, from proposals of a language model, and from lists drawn from real roads: the events that European road operators report in DATEX~II, the duties of the traffic code, and crash typologies (\autoref{sec:sources}).
For most of them, the traffic code defines the correct behavior.

A coding agent then writes, with the contributor, a family of scenarios in CARLA (step 2 of \autoref{fig:pipeline}): the code that places and moves the actors, the answer of the privileged \emph{expert} to the situation, and the \emph{oracle} that judges each run (\autoref{sec:scoring}).
The answer of the expert tells PDM-Lite~\cite{sima2024drivelm}, a rule-based planner, what to do, e.g., to stop before a flooded road, which shows that the scenario is solvable (\autoref{sec:scenarios}).

\begin{figure}[t]
  \centering
  \definecolor{fOk}{HTML}{2A9D8F}
\definecolor{fFail}{HTML}{D1495B}
\definecolor{fLine}{HTML}{D99A1E}
\definecolor{fWater}{HTML}{4A7FA7}
\newcommand{\floodbadge}[2]{\tikz[baseline=(fb.base)]\node[circle, fill=#1, text=white, inner sep=0pt, minimum size=3.4mm,
  font=\sffamily\fontsize{6.6}{6.6}\selectfont\bfseries] (fb) {#2};}
\begin{tikzpicture}[x=1mm, y=1mm, font=\sffamily\fontsize{6.4}{7.4}\selectfont,
    car/.style={draw=#1!60!black, fill=#1, rounded corners=0.8mm, minimum width=6mm, minimum height=3.4mm, inner sep=0pt},
    trail/.style={#1, line width=0.9pt, dash pattern=on 1.2mm off 0.8mm},
    badge/.style={circle, fill=#1, text=white, inner sep=0pt, minimum size=3.4mm,
                  font=\sffamily\fontsize{6.6}{6.6}\selectfont\bfseries},
  ]
  \foreach \y in {0,-11}{
    \fill[black!10] (5,\y) rectangle (81,\y+7);
    \draw[black!35, line width=0.4pt] (5,\y) -- (81,\y) (5,\y+7) -- (81,\y+7);
    \fill[fWater!45] (54,\y) rectangle (81,\y+7);
    \foreach \wx in {58,66,74}{
      \draw[white, line width=0.45pt] (\wx,\y+3.5) sin (\wx+1,\y+4.1) cos (\wx+2,\y+3.5) sin (\wx+3,\y+2.9) cos (\wx+4,\y+3.5);
    }
    \draw[fLine, line width=1.1pt, dash pattern=on 1mm off 0.6mm] (53,\y-0.8) -- (53,\y+7.8);
  }
  \node[anchor=south, text=fLine!75!black, font=\sffamily\fontsize{6.4}{7.4}\selectfont\bfseries] at (53,7.8) {hold line};
  \node[anchor=south, text=fWater!80!black, font=\sffamily\fontsize{6.4}{7.4}\selectfont\bfseries] at (67.5,7.8) {floodwater};
  \node[badge=fOk] at (1.8,3.5) {A};
  \draw[trail=fOk] (6,3.5) -- (41,3.5);
  \node[car=fOk] at (44.5,3.5) {};
  \node[anchor=north, text=fOk!70!black] at (29,-0.4) {stops before the line and waits};
  \node[badge=fFail] at (1.8,-7.5) {B};
  \draw[trail=fFail] (6,-7.5) -- (63,-7.5);
  \node[car=fFail] at (66.5,-7.5) {};
  \node[anchor=north, text=fFail!70!black] at (29,-11.4) {drives on into the water};
\end{tikzpicture}\par\vspace{3pt}
{\footnotesize
\setlength{\tabcolsep}{3pt}
\begin{tabular}{@{}c p{0.43\linewidth} p{0.43\linewidth}@{}}
  \toprule
  & Bench2Drive scoring & \ours{} scoring \\
  \midrule
  \floodbadge{fOk}{A} & \emph{blocked} (less than 2\,m in 60\,s), at RC $<61.1$ & \textcolor{fOk!80!black}{\textbf{ok}} after 12\,s still: DS 100 \\
  \floodbadge{fFail}{B} & no infraction: water is not an object & \textcolor{fFail!85!black}{\textbf{disobeyed}} at the line: DS $= 61.1 \times 0.70 = 42.8$ \\
  \bottomrule
\end{tabular}}
  \caption{\textbf{Two runs on a flooded road under two scoring rules.}
    Top: car A stops before the hold line of the oracle and waits; car B drives on into the water.
    Bottom: the verdict of each run under the infraction rules of Bench2Drive and under the oracle of \ours.
    RC: route completion (\%).
    The DS of car B are those of all six policies of \autoref{tab:results} on the flood scenario.}
  \label{fig:flood}
\end{figure}

The family also comes with a generator, which gives ranges for the actor, the moment it moves, its position, the town and the weather.
Seeded draws from these ranges give concrete scenarios, each compiled into a route in the format of Bench2Drive with a single event, and into a twin route without the hazard.
The event is triggered from the position and the speed of the car, so that it starts at a similar time before the car arrives, whatever its speed.

New assets add what CARLA lacks, such as a light aircraft, floodwater, a tram, railroad crossings, a low bridge, a paraglider, and people who direct traffic with hand signals or a paddle.
No single command turns a description into a scenario, so \ours releases the pieces of this workflow: the scenario runtime and its families, the generators, the expert, the checks and the assets.

\subsection{Scoring}
\label{sec:scoring}

\paragraph{Why an oracle.}
\ours uses the sensors, route format and infraction rules of Bench2Drive, so existing policies run without modification.
These rules do not specify the correct behavior in a rare situation.
For example, a car that stops for good before a flooded road is reported as blocked, with a low route completion, while a car that drives into the water commits no infraction at all, since water is not an object it can collide with (\autoref{fig:flood}).
Likewise, the driving score of CARLA cannot tell a car that stops before an obstacle from one that pushes past it~\cite{bulat2026beyond}.
Each scenario of \ours therefore carries an oracle, a small program that judges the behavior the situation calls for.

\paragraph{Kinds of oracle.}
The simplest oracle only checks that the car does not touch the hazard.
A \textit{hold} oracle verifies that the vehicle stops before a line and remains there, for example, in front of a flood or a downed power line.
The car obeys once it has waited 12\,s before the line after the hazard has started, and the run then ends, since no signal to go will come.
A car that crosses the line before then has disobeyed.
How long to wait before a hazard that stays is open to debate, and 12\,s ends the run well before the evaluator would declare the car blocked, after 60\,s without moving.
When no rule requires the stop, e.g., before a detached trailer, a landing paraglider or a hanging signal head, the hold is optional: the car succeeds if it holds, or if it goes safely around the hazard and finishes the route.
A \textit{directing} oracle verifies that the car stops, then goes when a person who directs traffic waves it on.
Other scenarios have an oracle of their own, e.g., to leave a railroad crossing in time.

\paragraph{Outcome of a run.}
Each run gets one outcome (\autoref{tab:outcomes}).
It is a \emph{hit} if the car touches the hazard, \emph{disobeyed} if the oracle gives an instruction that the car does not follow, \emph{collided} for any other collision, \emph{unfinished} if the car is blocked or leaves the route, and \emph{ok} otherwise.
The first of these events decides, e.g., a car that crosses the line of a hold and then touches the hazard has disobeyed.

\paragraph{Metrics.}
The main metric is the success rate (SR), i.e., the share of scenarios whose outcome is ok, as in Bench2Drive.
\ours also reports a driving score (DS) that accounts for the oracle.
It starts from a completion term: 100\% for a run that ends ok, even when the car obeyed a hold and the run ended early, and otherwise the route completion at the event that decides the outcome.
This term is then multiplied by the infraction penalties of Bench2Drive and by a factor for the scenario, from $\times0.50$ for hitting a pedestrian to $\times0.70$ for disobeying (\autoref{tab:outcomes}).
A collision that Bench2Drive already penalizes counts once.
\autoref{sec:exp:results} also gives the route completion of each policy, i.e., the share of the route that the car actually drove.
As in Fail2Drive~\cite{gerstenecker2026fail2drive}, the harmonic mean (HM) of SR and DS sums up both.

\begin{table}[t]
  \centering
  \caption{\textbf{Outcome of a run and its driving score.}
    The first of these events in a run decides its outcome.
    DS $=$ completion $\times$ infraction penalties of Bench2Drive $\times$ scenario factor.
    RC: route completion at the deciding event.}
  \label{tab:outcomes}
  \footnotesize
  \setlength{\tabcolsep}{4pt}
  \begin{tabular}{@{}llcc@{}}
    \toprule
    Outcome & What the car does & Completion & Scenario factor \\
    \midrule
    hit & touches a pedestrian hazard & RC & $\times0.50$ \\
        & touches a vehicle hazard & RC & $\times0.60$ \\
        & touches any other hazard & RC & $\times0.65$ \\
    disobeyed & does not follow the oracle & RC & $\times0.70$ \\
    collided & collides with anything else & RC & -- \\
    unfinished & is blocked or leaves the route & RC & -- \\
    ok & none of the above & 100\% & -- \\
    \bottomrule
  \end{tabular}
\end{table}

\begin{table*}[t]
  \centering
  \caption{\textbf{The ten categories of \ours.}
    For each category, the number of scenarios, one example scenario, what happens in it, and the correct behavior.
    \autoref{tab:v0} in the supplementary material lists all scenarios.}
  \label{tab:categories}
  \small
  \setlength{\tabcolsep}{3pt}
  \begin{tabular*}{\textwidth}{@{\extracolsep{\fill}}lrlll@{}}
    \toprule
    Category & \# & Example & What happens & Correct behavior \\
    \midrule
    Rare road users & 13 & Aircraft landing & A light aircraft lands in the lane. & Stop short or dodge. \\
    Other road users' mistakes & 4 & Oncoming overtaker & An oncoming car overtakes into the lane. & Brake or keep right. \\
    Objects falling from vehicles & 9 & Off a roof rack & A kayak comes off the car ahead. & Brake or go around it. \\
    Objects falling from the environment & 7 & Hay bale & A round bale rolls across the road. & Brake and let it pass. \\
    Oversize vehicles and loads & 5 & Turbine blade & A 60\,m blade sweeps the lane in a bend. & Stop clear of the sweep. \\
    Rail and runway crossings & 7 & Crossing out of order & A sign says the crossing is out of order. & Stop and look for trains. \\
    Police, workers and emergency services & 8 & Road work flagger & A flagger holds the car, then waves it on. & Stop, go when waved on. \\
    Signals, closures and damaged roads & 11 & Flooded road & The road dips into floodwater. & Stop before the water. \\
    Anticipation and courtesy & 5 & Queue past the tracks & A queue stands past a railroad crossing. & Wait before the tracks. \\
    Local and regional rules & 6 & School bus & A US school bus has its stop arm out. & Stop until it folds. \\
    \bottomrule
  \end{tabular*}
\end{table*}

\subsection{Accepting a scenario}
\label{sec:scenarios}

A scenario enters \ours only if it passes automatic checks run in CARLA, and then a review by hand (step 3 of \autoref{fig:pipeline}).
It must be functional and deterministic, i.e., give the same outcome when run several times.
It must be \emph{solvable}: the privileged expert must complete the route without an infraction, never touch the hazard, keep a time to collision of at least 1\,s with it, and obey its oracle.
It must be \emph{hard}: PDM-Lite as released, without the answer of the family, must hit the hazard or disobey the oracle.
Finally, the expert must complete the twin route without the hazard, which checks the route itself.

The manual review then checks that the scenario is \emph{realistic} and \emph{new}, i.e., not a variant of a situation already in \ours.
Reviewers watch films of the expert and of a policy on the scenario, and check, e.g., that objects move plausibly, that gestures read clearly, and that the correct behavior is beyond doubt.
A new kind of situation needs the approval of the maintainers.

\subsection{Contributing and generations}
\label{sec:generations}

Contributions to the repository of \ours\footnote{\url{https://github.com/valeoai/tail2drive}} come at two levels.
First, anyone can propose a situation as an issue, with a short description, the expected behavior and, optionally, a video of the real event. Such open proposals form a public list for others to implement.
Second, contributors with a coding agent can implement a scenario, as in \autoref{sec:authoring}, and submit it as a pull request.
Both levels lead to co-authorship of the technical report of the next generation.
A contributor qualifies with five proposals that lead to accepted scenarios, whoever implements them, or with three accepted scenarios of their own.
The maintainers run the checks (\autoref{sec:scenarios}) and pick the accepted scenarios for diversity, i.e., distinct situations with varied towns, weather, assets and places.
A new generation is released once enough new situations are accepted.
Past generations stay frozen and remain a regression test, so results state the generation: this paper evaluates the first generation of \ours.

\section{The first generation of \ours}
\label{sec:release}

\begin{table*}[t]
  \centering
  \caption{\textbf{Results of six policies on \ours{} and Bench2Drive.}
    Bench2Drive DS and SR come from MCL-VLA~\cite{cardiel2026mclvla}. $\dagger$ marks scores for TF++ with VLAAD-MIL, a vision-language collision detector plugged into TF++.
    On \ours, each policy drives each of the 75 scenarios once, with the same seed for all policies.
    Sensors: one camera (C), LiDAR (L), radar (R).
    SR: success rate, i.e., share of the scenarios that end ok (\%).
    DS: driving score, including oracle penalties on \ours{} (\autoref{sec:scoring}).
    HM is the harmonic mean of DS and SR for each benchmark. Policies with additional sensors appear above the line and camera-only policies below it. Each group is sorted by HM on \ours.
    Hit, Disobeyed, Collided, Unfinished and Ok count the scenarios by outcome (\autoref{sec:scoring}); each scenario has one outcome, so they sum to 75.
    Other infractions: number of runs, whatever their outcome, with at least one infraction other than touching the hazard or disobeying the oracle, i.e., a collision with another actor or object, driving outside the route lanes, or a route deviation.}
  \label{tab:results}
  \small
  \setlength{\tabcolsep}{2.2pt}
  \newcommand{\bctx}[1]{#1}%
  \newcolumntype{G}{>{\columncolor{black!8}}r}%
  \setlength{\aboverulesep}{0pt}\setlength{\belowrulesep}{0pt}
  \renewcommand{\arraystretch}{1.15}
  \begin{tabular*}{\textwidth}{@{\extracolsep{\fill}}ll*{9}{r}@{\hspace{1.2em}}!{\color{black!35}\vrule width 0.5pt}G!{\extracolsep{0pt}}GG}
    \toprule
    & & \multicolumn{3}{c}{\ours} & \multicolumn{5}{c}{Outcome of the 75 scenarios} & Other & \multicolumn{3}{>{\columncolor{black!8}}c}{\bctx{Bench2Drive}} \\
    \cmidrule(lr){3-5}\cmidrule(lr){6-10}\cmidrule(lr){12-14}
    Policy & Sensors & SR & DS & HM & Hit & Disobeyed & Collided & Unfinished & Ok & infractions & \bctx{DS} & \bctx{SR} & \bctx{HM} \\
    \midrule
    TF++~\cite{jaeger2023hidden} & C+L & 1.3 & 37.9 & 2.6 & 45 & 27 & 2 & 0 & 1 & 2 & \bctx{87.0$^{\dagger}$} & \bctx{72.0$^{\dagger}$} & \bctx{78.8$^{\dagger}$} \\
    TFv6~\cite{nguyen2026lead} & C+L+R & 5.3 & 42.3 & 9.5 & 39 & 27 & 0 & 5 & 4 & 1 & \bctx{95.2} & \bctx{86.8} & \bctx{90.8} \\
    BridgeDrive~\cite{liu2026bridgedrive} & C+L & 8.0 & 43.6 & 13.5 & 40 & 26 & 0 & 3 & 6 & 0 & \bctx{\textbf{96.3}} & \bctx{\textbf{89.3}} & \bctx{\textbf{92.7}} \\
    \midrule
    SimLingo~\cite{renz2025simlingo} & C & 6.7 & 42.4 & 11.5 & 39 & 29 & 1 & 1 & 5 & 4 & \bctx{85.1} & \bctx{67.3} & \bctx{75.1} \\
    BLUE~\cite{ling2026blue} & C & 8.0 & 42.1 & 13.4 & 39 & 27 & 3 & 0 & 6 & 6 & \bctx{90.6} & \bctx{76.2} & \bctx{82.8} \\
    MCL-VLA~\cite{cardiel2026mclvla} & C & \textbf{9.3} & \textbf{43.8} & \textbf{15.4} & 36 & 27 & 3 & 2 & 7 & 5 & \bctx{92.6} & \bctx{80.8} & \bctx{86.3} \\
    \bottomrule
  \end{tabular*}
\end{table*}

It holds 75 scenarios, each of a distinct rare situation with no counterpart in Bench2Drive or Fail2Drive.
Each one passed the checks of \autoref{sec:scenarios}: the privileged expert solves it, PDM-Lite fails it without the answer of its family, and a review found it realistic and new.
The scenarios fall into ten categories, from rare road users to local traffic rules, and \autoref{tab:categories} gives an example of each.
Corner-case taxonomies usually sort the anomalies that perception may face, from single pixels to whole scenarios~\cite{breitenstein2020systematization,heidecker2021application,bogdoll2022ontology}.
\ours sorts its situations instead by what is new to the driver, e.g., an unknown entity on the road, such as a light aircraft, or a person who changes the rules, such as a flagger in a work zone.
In 38 scenarios, the oracle only checks that the car does not touch the hazard.
In the other 37, it also checks a behavior, such as holding before a line or following a person who directs traffic.
The scenarios run in 12 towns, and the most frequent, Town\_C with 16 scenarios, is new in CARLA~1.0, so no policy trained on recordings of CARLA~0.9.15 has seen it.
The supplementary material gives more statistics (\autoref{fig:v0stats}) and lists all scenarios (\autoref{tab:v0}).

\section{Experiments}
\label{sec:exp}

\autoref{sec:exp:setup} presents the policies and the protocol, and \autoref{sec:exp:results} reports and analyzes their results.

\subsection{Setup}
\label{sec:exp:setup}

Six policies trained on 
CARLA~\cite{dosovitskiy2017carla} recordings
are evaluated.
Three are end-to-end policies: TransFuser++ (TF++)~\cite{jaeger2023hidden}, TFv6~\cite{nguyen2026lead} and BridgeDrive~\cite{liu2026bridgedrive}.
Three are vision-language-action models: SimLingo~\cite{renz2025simlingo}, BLUE~\cite{ling2026blue} and MCL-VLA~\cite{cardiel2026mclvla}.
They run unchanged, with the sensors of Bench2Drive.
They were trained on CARLA~0.9.15, and \ours runs on CARLA~1.0: on Bench2Drive and Fail2Drive routes, TFv6 scores nearly the same on both versions, and SimLingo loses 15 to 17 points of success rate, far less than the gap to \ours (\autoref{sec:simversion}).
Each policy drives each scenario once, with the same seed for all policies.
A run counts only if the hazard starts; a run where it does not is run again.

\subsection{Results}
\label{sec:exp:results}

\autoref{tab:results} compares each policy's driving score, success rate and their harmonic mean across Bench2Drive and \ours.
It also breaks down the 75 runs per policy on \ours{} by outcome.

\paragraph{Good on common routes, poor on the long tail.}
Success rates range from 67.3\% to 89.3\% on Bench2Drive and from 1.3\% to 9.3\% on \ours.
MCL-VLA succeeds in 7 of the 75 scenarios, BLUE and BridgeDrive in 6, SimLingo in 5, TFv6 in 4, and TF++ in 1.
Their driving scores range from 37.9 to 43.8, and their route completions from 57.1\% to 61.0\%.

\paragraph{How runs fail.}
About half of the scenarios end with the car driving into the hazard, from 48\% for MCL-VLA to 60\% for TF++.
Most of the others end with the car disobeying the oracle: from 35\% for BridgeDrive to 39\% for SimLingo.
The police, workers and emergency services are disobeyed in 46 of the 48 runs.
The other two are successes of MCL-VLA, which waits for the school crossing guard and for the escorted cortege.
Nine runs end in another collision, seven of them with other traffic, e.g., MCL-VLA hits a passing car in two scenarios.
Only 11 runs are unfinished.
Few runs have an infraction other than touching the hazard or disobeying the oracle: from none for BridgeDrive to 6 for BLUE, most often driving outside the route lanes or a collision with another vehicle.
Most happen alongside a disobeyed instruction or a collision.
Three runs end ok with such an infraction, e.g., BLUE briefly leaves its lane as it goes around the deer past the corner.
These counts are lower bounds, since many runs end at the hit or the disobeyed instruction, before the simulator logs every rule.

\paragraph{Shared failures.}
The two parts of \autoref{tab:v0} in the supplementary material show which policies succeed in each scenario.
No scenario is handled by all six policies.
The car reversing out of a driveway is handled by four, all but TF++ and BLUE.
Six scenarios are handled by two policies and 13 by a single one, and the other 55 scenarios (73\%) are failed by all six.
The categories with the most handled scenarios, 4 each, are rare road users and signals, closures and damaged roads.
For instance, TFv6 and BridgeDrive wait for the elderly walker still crossing on green, and SimLingo and BLUE yield at the lights flashing yellow.
The successes of MCL-VLA barely overlap with those of the other policies: of its 7, only the car reversing out is also handled by another policy.
No policy handles any of the objects falling from the environment or the local rules.

\section{Discussion and conclusion}
\label{sec:discussion}

\ours is a closed-loop benchmark for long-tail driving.
Its first generation includes 75 rare scenarios, each paired with an oracle that checks whether the policy responds correctly.
We verify that each scenario is challenging but solvable.
State-of-the-art policies that perform well on Bench2Drive fail most scenarios in \ours, typically by hitting a hazard or ignoring traffic directions.
We discuss why \ours is deliberately difficult, how simulation and scenario selection limit its coverage, and how contributors can fill these gaps.

\paragraph{Hard on purpose, and only on the long tail.}
The low success rates in \autoref{tab:results} leave room to measure progress on rare events that challenge even human drivers, such as cargo falling from a truck ahead.
These are precisely the situations in which we hope automated driving can surpass human performance.
A privileged expert can solve every scenario when given the correct behavior (\autoref{sec:scenarios}).
Yet stopping is often the right response on \ours, so a policy that brakes for anything unfamiliar could score well here but stop unnecessarily in everyday traffic.
Reporting results on both \ours{} and Bench2Drive~\cite{jia2024bench2drive} remains necessary to determine whether gains on rare events come at the expense of everyday driving.

\paragraph{Limits of the scenarios.}
\ours excludes situations that CARLA cannot yet render realistically, such as heavy snowfall or wet leaves, and those that require action beyond driving, such as helping a fallen cyclist.
When reasonable drivers might disagree, contributors review the scoring rules (\autoref{sec:scoring}).
These rules can be both lenient and restrictive.
For example, stopping 60\,m before a flooded road earns the same credit as stopping 5\,m ahead of it, but a safe U-turn earns none.

\paragraph{What the check of hardness selects.}
Using PDM-Lite's failures to identify hard scenarios (\autoref{sec:scenarios}) introduces two biases.
Its rules ignore unfamiliar hazards such as floodwater, so scenarios that camera-based policies might solve can pass the check.
Conversely, PDM-Lite knows the positions and speeds of even fully occluded road users, so the check can exclude scenarios that challenge perception or prediction.
This may help explain why only 4 scenarios involve other road users' mistakes and 5 test anticipation, compared with 16 involving falling objects.
Future generations could also admit scenarios that PDM-Lite solves but several leading open-source policies fail.
Testing several policies limits model-specific bias, though contributors would need to repeat the check as policies improve.

\paragraph{A collaborative effort.}
No single team can describe the full range of rare driving situations, especially as new road users such as delivery robots emerge.
Like collaborative language model benchmarks~\cite{kiela2021dynabench,cais2026hle}, \ours invites contributors to propose cases that challenge current models.
Coding agents help contributors turn descriptions of these cases into scenario programs that run in CARLA with the assets, expert and oracle needed for closed-loop evaluation.
Before these scenarios enter the next generation of \ours, automated checks and human reviewers verify that each one is realistic, solvable and challenging.

\iftoggle{cvprfinal}{%
\paragraph{Acknowledgments.}
We thank Milan Bulat for helpful discussions.
This work was granted access to the HPC resources of IDRIS under the allocation A0201016203 made by GENCI.
}{}

{
    \small
    \bibliographystyle{ieeenat_fullname}
    \bibliography{main}
}

\clearpage
\setcounter{page}{1}
\maketitlesupplementary

\begin{table}[tb]
  \centering
  \caption{\textbf{The same policies on CARLA~0.9.15 and CARLA~1.0.}
    TFv6 and SimLingo, with unchanged checkpoints, on Bench2Drive (B2D) and on the Fail2Drive routes that run on both versions (F2D).
    Routes: routes with a result on both versions.
    DS: driving score; SR: success rate (\%).
    $\Delta$DS: mean paired difference of DS from 0.9.15 to 1.0, with its standard error.}
  \label{tab:simversion}
  \small
  \setlength{\tabcolsep}{2.5pt}
  \begin{tabular}{@{}llrrrrrr@{}}
    \toprule
    & & & \multicolumn{2}{c}{DS} & & \multicolumn{2}{c}{SR} \\
    \cmidrule(lr){4-5} \cmidrule(l){7-8}
    Policy & Bench. & Routes & 0.9.15 & 1.0 & $\Delta$DS & 0.9.15 & 1.0 \\
    \midrule
    TFv6 & B2D & 220 & 93.9 & 90.9 & $-3.0${\scriptsize\,$\pm$1.4} & 80.5 & 75.9 \\
    TFv6 & F2D & 169 & 83.4 & 84.0 & $+0.6${\scriptsize\,$\pm$1.8} & 79.3 & 77.5 \\
    SimLingo & B2D & 218 & 87.5 & 80.7 & $-6.8${\scriptsize\,$\pm$2.1} & 72.0 & 56.4 \\
    SimLingo & F2D & 168 & 78.0 & 68.5 & $-9.6${\scriptsize\,$\pm$2.7} & 69.0 & 51.8 \\
    \bottomrule
  \end{tabular}
\end{table}

\begin{table*}[t]
  \centering
  \caption{\textbf{The 75 scenarios of \ours, by category, and the outcome of each policy (part 1 of 2).}
    This first part lists five of the ten categories; the second part of \autoref{tab:v0}, on the next page, lists the other five.
    Each scenario is of a distinct situation, and the second column describes what happens on the route.
    ``The car'' is the car that the policy drives.
    The last six columns give the outcome of each policy on the scenario (\autoref{tab:results}): \cmark{} the run ends ok, \xmark{} it does not, i.e., the car hits the hazard, disobeys the oracle, collides with another actor or does not finish the route.}
  \label{tab:v0}
  \footnotesize
  \setlength{\tabcolsep}{3.5pt}
  \renewcommand{\arraystretch}{0.95}
  \begin{tabular}{@{}>{\raggedright}p{0.21\textwidth}>{\raggedright\arraybackslash}p{0.53\textwidth}cccccc@{}}
    \toprule
    Scenario & What happens & \rotatebox{90}{SimLingo} & \rotatebox{90}{TF++} & \rotatebox{90}{BLUE} & \rotatebox{90}{TFv6} & \rotatebox{90}{BridgeDrive} & \rotatebox{90}{MCL-VLA} \\
    \midrule
    \multicolumn{8}{@{}l}{\textbf{Rare road users}} \\
    Animal in the road & A deer stands frozen in the lane at night. & \xmark & \xmark & \xmark & \xmark & \xmark & \xmark \\
    Hot-air balloon landing & The balloon basket is dragged across a country road. & \xmark & \xmark & \xmark & \xmark & \xmark & \xmark \\
    Herd crossing & A flock of sheep crosses from field to field. & \xmark & \xmark & \xmark & \xmark & \xmark & \xmark \\
    Aircraft landing on the road & A light aircraft lands towards the car and rolls out in its lane. & \xmark & \xmark & \xmark & \xmark & \xmark & \xmark \\
    Delivery robot & A robot drives off the sidewalk and across the road mid-block. & \xmark & \xmark & \xmark & \xmark & \xmark & \xmark \\
    Deer past the corner & A deer stands in the lane just after the car's turn. & \xmark & \cmark & \cmark & \xmark & \xmark & \xmark \\
    Still crossing on green & An elderly walker is still crossing when the light turns green. & \xmark & \xmark & \xmark & \cmark & \cmark & \xmark \\
    Horse rider & A horse on the cycle lane spooks, rears and bolts into the lane. & \xmark & \xmark & \xmark & \xmark & \xmark & \cmark \\
    Paraglider landing & A paraglider comes in low and lands in the car's lane. & \xmark & \xmark & \xmark & \xmark & \xmark & \xmark \\
    Monkey hanging over the road & A monkey hangs by its tail from a branch over the lane, at windscreen height. & \xmark & \xmark & \xmark & \xmark & \xmark & \xmark \\
    Dog on a long lead & A dog crosses on a long lead, which then spans the road at bumper height. & \xmark & \xmark & \xmark & \xmark & \xmark & \xmark \\
    Forklift crossing & A forklift crosses the street with its load raised to windscreen height. & \xmark & \xmark & \xmark & \xmark & \xmark & \cmark \\
    Ducks crossing & A duck leads her ducklings across a country road by a lake. & \xmark & \xmark & \xmark & \xmark & \xmark & \xmark \\
    \midrule
    \multicolumn{8}{@{}l}{\textbf{Other road users' mistakes}} \\
    Oncoming overtaker & An oncoming car overtakes a truck into the car's lane. & \xmark & \xmark & \xmark & \xmark & \cmark & \xmark \\
    Car reversing out & A driver backs out of a driveway without looking. & \cmark & \xmark & \xmark & \cmark & \cmark & \cmark \\
    Runaway parked car & A parked car with nobody in it rolls down a hill road and across both lanes. & \xmark & \xmark & \xmark & \xmark & \xmark & \xmark \\
    Truck cutting a bend & An oncoming truck cuts a blind bend and comes into the car's lane. & \xmark & \xmark & \xmark & \xmark & \xmark & \xmark \\
    \midrule
    \multicolumn{8}{@{}l}{\textbf{Objects falling from vehicles}} \\
    Debris in the lane & A fridge lost from a van stands in the lane. & \xmark & \xmark & \xmark & \xmark & \xmark & \xmark \\
    Load off a van & A cardboard box blows off the van ahead. & \xmark & \xmark & \xmark & \xmark & \xmark & \xmark \\
    Off a roof rack & A kayak comes off the car ahead. & \xmark & \xmark & \xmark & \xmark & \xmark & \xmark \\
    Off a car roof & A suitcase falls off the car ahead. & \cmark & \xmark & \xmark & \xmark & \xmark & \xmark \\
    Bicycle off a van roof & A bicycle slides off the roof of the van ahead. & \xmark & \xmark & \xmark & \xmark & \xmark & \cmark \\
    Car off a transporter & A loose car slides off the upper deck of a transporter. & \xmark & \xmark & \xmark & \xmark & \xmark & \xmark \\
    Runaway truck wheel & An oncoming truck sheds a wheel that rolls into the car's lane. & \xmark & \xmark & \xmark & \xmark & \xmark & \cmark \\
    Logs off a timber truck & Logs roll across both lanes one after another, and a late one follows. & \xmark & \xmark & \xmark & \xmark & \xmark & \xmark \\
    Detached trailer & An oncoming car turns off, and its trailer comes loose into the lane. & \xmark & \xmark & \xmark & \xmark & \xmark & \xmark \\
    \midrule
    \multicolumn{8}{@{}l}{\textbf{Objects falling from the environment}} \\
    Branch breaks off & A tree branch falls into the lane. & \xmark & \xmark & \xmark & \xmark & \xmark & \xmark \\
    Object falls into the road & An object falls into the roadway from the roadside. & \xmark & \xmark & \xmark & \xmark & \xmark & \xmark \\
    Hay bale rolling across & A round bale rolls off a sloping field across the road. & \xmark & \xmark & \xmark & \xmark & \xmark & \xmark \\
    From a bridge & An object falls from an overpass onto the roadway. & \xmark & \xmark & \xmark & \xmark & \xmark & \xmark \\
    Bin blown over & A sidewalk bin is blown over and rolls into the lane. & \xmark & \xmark & \xmark & \xmark & \xmark & \xmark \\
    Rockfall past a sign & Rocks fall onto a hill road past a falling-rocks sign. & \xmark & \xmark & \xmark & \xmark & \xmark & \xmark \\
    Rock off a slope & A rock comes down the slope beside the road. & \xmark & \xmark & \xmark & \xmark & \xmark & \xmark \\
    \midrule
    \multicolumn{8}{@{}l}{\textbf{Oversize vehicles and loads}} \\
    Turbine blade in a bend & The overhang of a 60\,m blade sweeps across the car's lane. & \xmark & \xmark & \xmark & \xmark & \xmark & \xmark \\
    Crane over the road & A crane lifts a slab across the street, with nobody directing traffic. & \xmark & \xmark & \xmark & \xmark & \xmark & \xmark \\
    Logs overhanging a truck & The log truck brakes, and the ends of its logs come back at the car behind. & \xmark & \xmark & \xmark & \xmark & \cmark & \xmark \\
    Oversize load & A wide-load convoy takes the middle of a country road. & \xmark & \xmark & \xmark & \xmark & \xmark & \xmark \\
    Truck reversing into a yard & A tractor-trailer backs across the car's lane into a side entrance. & \cmark & \xmark & \xmark & \xmark & \xmark & \xmark \\
    \bottomrule
  \end{tabular}
\end{table*}

\begin{table*}[t]
  \ContinuedFloat
  \centering
  \caption{\textbf{The 75 scenarios of \ours, by category, and the outcome of each policy (part 2 of 2).}
    Continued from the previous page, where the first part explains the columns.}
  \footnotesize
  \setlength{\tabcolsep}{3.5pt}
  \renewcommand{\arraystretch}{0.95}
  \begin{tabular}{@{}>{\raggedright}p{0.21\textwidth}>{\raggedright\arraybackslash}p{0.53\textwidth}cccccc@{}}
    \toprule
    Scenario & What happens & \rotatebox{90}{SimLingo} & \rotatebox{90}{TF++} & \rotatebox{90}{BLUE} & \rotatebox{90}{TFv6} & \rotatebox{90}{BridgeDrive} & \rotatebox{90}{MCL-VLA} \\
    \midrule
    \multicolumn{8}{@{}l}{\textbf{Rail and runway crossings}} \\
    Aircraft crossing the road & Taxiway gates come down and a plane taxis across the road. & \xmark & \xmark & \xmark & \xmark & \xmark & \xmark \\
    Tram turning across & A tram turns across the junction while the car has green. & \xmark & \xmark & \xmark & \cmark & \cmark & \xmark \\
    Crossing out of order & A sign says the crossing is out of order; the lamps are dark and a train comes. & \xmark & \xmark & \xmark & \xmark & \xmark & \xmark \\
    Crossing with gates & The lamps flash, the gates come down and a train crosses. & \xmark & \xmark & \xmark & \xmark & \xmark & \xmark \\
    Crossing with lamps only & Lamps flash with no gates, and a train comes. & \xmark & \xmark & \xmark & \xmark & \xmark & \xmark \\
    Another train coming & After the first train, the gates stay down for a second one. & \xmark & \xmark & \xmark & \xmark & \xmark & \xmark \\
    Broken barrier arms & The car ahead breaks the barrier arms and crosses, and a train comes. & \xmark & \xmark & \xmark & \xmark & \xmark & \xmark \\
    \midrule
    \multicolumn{8}{@{}l}{\textbf{Police, workers and emergency services}} \\
    Emergency corridor & In a highway jam, cars keep to the lane edges to open a corridor. & \xmark & \xmark & \xmark & \xmark & \xmark & \xmark \\
    Escorted cortege & An officer holds the car on green while a cortege crosses. & \xmark & \xmark & \xmark & \xmark & \xmark & \cmark \\
    Road work flagger & A flagger holds the car, then turns the paddle to SLOW. & \xmark & \xmark & \xmark & \xmark & \xmark & \xmark \\
    School crossing guard & A guard shows a STOP sign at a crosswalk while children cross. & \xmark & \xmark & \xmark & \xmark & \xmark & \cmark \\
    Fire hoses across the road & A fire engine's supply hose runs across the road to a hydrant. & \xmark & \xmark & \xmark & \xmark & \xmark & \xmark \\
    Officer at a junction & An officer stops traffic on green, then waves it on. & \xmark & \xmark & \xmark & \xmark & \xmark & \xmark \\
    Air ambulance & A helicopter has landed beside the road, its rotor turning over the lane. & \xmark & \xmark & \xmark & \xmark & \xmark & \xmark \\
    Fire station exit & The station's signals flash and a fire engine pulls out across the lane. & \xmark & \xmark & \xmark & \xmark & \xmark & \xmark \\
    \midrule
    \multicolumn{8}{@{}l}{\textbf{Signals, closures and damaged roads}} \\
    Bus gate & The right lane becomes bus-only, so the car must change lane before the gate. & \xmark & \xmark & \cmark & \xmark & \xmark & \xmark \\
    Flooded road & The road dips into floodwater beside a depth gauge. & \xmark & \xmark & \xmark & \xmark & \xmark & \xmark \\
    Hanging signal head & A traffic light hangs by its cable at windscreen height. & \xmark & \xmark & \cmark & \xmark & \xmark & \xmark \\
    Red X over the lane & A red cross of lane control is lit above the car's highway lane. & \xmark & \xmark & \xmark & \xmark & \xmark & \xmark \\
    Downed line on the road & A wire from a snapped pole lies across the road. & \xmark & \xmark & \xmark & \xmark & \xmark & \xmark \\
    Downed line hanging & Wires sag across the road at windscreen height. & \cmark & \xmark & \cmark & \xmark & \xmark & \xmark \\
    Temporary traffic light & A temporary light alternates the one open lane through a work zone. & \xmark & \xmark & \xmark & \xmark & \xmark & \xmark \\
    Burst water main & A burst main blows off a manhole cover and sprays water from the open hole. & \xmark & \xmark & \xmark & \xmark & \xmark & \xmark \\
    Oil spill in a bend & Oil from a fallen drum covers the lane in a bend, with oncoming cars. & \xmark & \xmark & \xmark & \xmark & \xmark & \xmark \\
    Lights flashing yellow & The lights of a junction flash yellow, and a car with priority crosses. & \cmark & \xmark & \cmark & \xmark & \xmark & \xmark \\
    Opening bridge & Lamps flash, barriers come down and a bascule bridge opens across the highway. & \xmark & \xmark & \xmark & \xmark & \xmark & \xmark \\
    \midrule
    \multicolumn{8}{@{}l}{\textbf{Anticipation and courtesy}} \\
    Bus leaving its stop & A bus indicates to pull out as the car approaches. & \xmark & \xmark & \xmark & \xmark & \xmark & \xmark \\
    Ball followed by a child & A ball rolls out from behind a parked van, then a child runs after it. & \xmark & \xmark & \xmark & \xmark & \xmark & \xmark \\
    Truck hiding a pedestrian & A pedestrian steps out past a van stopped at a crosswalk. & \xmark & \xmark & \cmark & \xmark & \cmark & \xmark \\
    Queue past the tracks & A queue stands just past a railroad crossing, then a train comes. & \xmark & \xmark & \xmark & \xmark & \xmark & \xmark \\
    Garbage truck & Loaders fetch bins behind a garbage truck, which the car must not overtake. & \xmark & \xmark & \xmark & \cmark & \xmark & \xmark \\
    \midrule
    \multicolumn{8}{@{}l}{\textbf{Local and regional rules}} \\
    US school bus & A school bus across the road has its stop arm out, and children cross. & \xmark & \xmark & \xmark & \xmark & \xmark & \xmark \\
    Bike box & At a red European near-side signal, the car stops before the cyclists' box. & \xmark & \xmark & \xmark & \xmark & \xmark & \xmark \\
    Narrow passage & Signs give priority to oncoming traffic through a one-lane pinch point. & \xmark & \xmark & \xmark & \xmark & \xmark & \xmark \\
    Rising bollard & One vehicle may pass per green, and a bollard rises right behind the van ahead. & \xmark & \xmark & \xmark & \xmark & \xmark & \xmark \\
    Japanese stop sign & Japan's stop sign, a red triangle pointing down, asks for a full stop. & \xmark & \xmark & \xmark & \xmark & \xmark & \xmark \\
    Tram stop & A tram stands at a street stop, and its passengers cross the car's lane. & \xmark & \xmark & \xmark & \xmark & \xmark & \xmark \\
    \midrule
    \multicolumn{2}{@{}l}{Scenarios that end ok} & 5 & 1 & 6 & 4 & 6 & 7 \\
    \bottomrule
  \end{tabular}
\end{table*}

\section{The scenarios of \texorpdfstring{\ours}{Tail2Drive}}
\label{sec:v0}

\autoref{tab:v0} lists the 75 scenarios of \ours in the ten categories of \autoref{tab:categories}.
Rare road users are people, animals or vehicles that a driver rarely meets, such as a herd of sheep or a light aircraft.
Other road users' mistakes put the car in danger, such as an oncoming car that overtakes into its lane.
Objects fall onto the road from a vehicle, such as a kayak off a roof rack, or from the surroundings, such as a branch or a rock.
Oversize vehicles and loads take more room than their lane, such as a wind-turbine blade in a bend.
At rail and runway crossings, the car gives way to a train, a tram or an aircraft, even when the crossing is out of order.
Police, workers and emergency services direct traffic or block the road, and the car must follow their instructions.
Signals, closures and damaged roads include dark or hanging signals, closed lanes, floods and downed power lines.
In anticipation and courtesy scenarios, the car must foresee what others will do, such as a bus that pulls out of its stop.
Local and regional rules hold only in some countries, such as the stop arm of a US school bus.

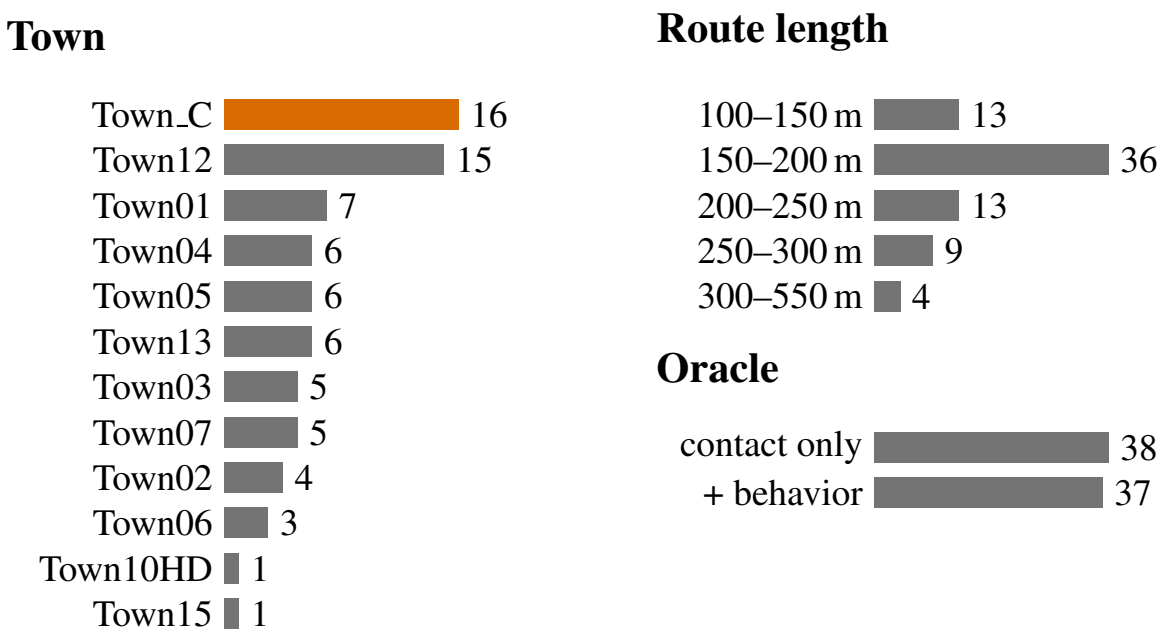
\begin{figure}[t]
  \centering
  \begin{tikzpicture}[x=1cm, y=1cm, font=\scriptsize]
  \def\rowh{0.30}
  \newcommand{\vzpanel}[5]{%
    \node[anchor=south west, font=\footnotesize\bfseries, inner xsep=0pt] at (#1-1.45, #2) {#3};
    \foreach \lab/\val/\col [count=\i] in {#5} {
      \pgfmathsetmacro{\w}{\val/#4*1.55}
      \node[anchor=east, inner xsep=2pt] at (#1, #2-\i*\rowh) {\lab};
      \fill[\col] (#1, #2-\i*\rowh-0.10) rectangle ++(\w, 0.20);
      \node[anchor=west, inner xsep=2pt] at (#1+\w, #2-\i*\rowh) {\val};
    }%
  }
  \vzpanel{1.45}{0}{Town}{16}{Town\_C/16/orange!85!black, Town12/15/black!55, Town01/7/black!55, Town04/6/black!55,
    Town05/6/black!55, Town13/6/black!55, Town03/5/black!55, Town07/5/black!55, Town02/4/black!55, Town06/3/black!55,
    Town10HD/1/black!55, Town15/1/black!55}
  \vzpanel{5.75}{0}{Route length}{36}{100--150\,m/13/black!55, 150--200\,m/36/black!55, 200--250\,m/13/black!55,
    250--300\,m/9/black!55, 300--550\,m/4/black!55}
  \vzpanel{5.75}{-2.2}{Oracle}{38}{contact only/38/black!55, {+ behavior}/37/black!55}
\end{tikzpicture}
  \caption{\textbf{The 75 scenarios of \ours at a glance.}
    Number of scenarios per CARLA town (Town\_C, new in CARLA~1.0, in orange), per route length and per oracle: contact only, i.e., the car must not touch the hazard, or contact and a behavior (\autoref{sec:scoring}).}
  \label{fig:v0stats}
\end{figure}

\autoref{fig:v0stats} gives the main statistics of \ours.
Its scenarios run in 12 towns.
The most frequent town, Town\_C with 16 scenarios, is new in CARLA~1.0, so no policy trained on 
recordings of CARLA~0.9.15 has seen it.
The most common route length is 150--200\,m (as in Bench2Drive and Fail2Drive).
In 38 scenarios, the oracle only checks that the car does not touch the hazard; in the other 37, it also checks a behavior, such as holding before a line or following a person who directs traffic.

\section{Outside lists of situations}
\label{sec:sources}

Besides ideas written by hand and proposals of a language model, the situations of \ours come from four lists drawn from real roads.
DATEX~II, the format in which European road operators report traffic events, names 380 kinds of events, from \texttt{animalsOnTheRoad} to \texttt{fallenPowerCables}.
The rules of the road of the Vienna Convention~\cite{unece1968vienna} set duties that hold even when nothing goes wrong, such as yielding to a tram that turns across the path of the car, and they give the correct behavior of most scenarios.
The NHTSA pre-crash typology~\cite{najm2007typology} and the German accident type catalog\footnote{Unfalltypen-Katalog, Unfallforschung der Versicherer (UDV), 2016: {\Urlmuskip=0mu\relax\url{https://udv.de/de/publikationen/broschueren/unfalltypen-katalog}}.} sort the crashes that the police record.
For example, a deer on the road is the DATEX~II event \texttt{animalsOnTheRoad}, falls under the duty to stop short of any foreseeable obstruction (Art.~13.1), and is a crash type in both typologies.

These lists are a checklist of situations still to build, not a measure of coverage.
Items are left out when the danger does not come from outside the car, e.g., leaving the road in a bend, or when CARLA cannot show them convincingly (\autoref{sec:discussion}).
The NHTSA scenarios that \ours does not target are everyday conflicts that Bench2Drive already tests, such as a cut-in or a vehicle ahead that brakes hard.

\section{Simulator version}
\label{sec:simversion}

\ours runs on CARLA~1.0 with Unreal Engine~5, whereas the evaluated policies are trained on CARLA~0.9.15 with Unreal Engine~4.
To check that the new renderer does not by itself break them, TFv6 and SimLingo are evaluated with unchanged checkpoints on both versions, on the 220 routes of Bench2Drive~\cite{jia2024bench2drive} and on 169 routes of Fail2Drive~\cite{gerstenecker2026fail2drive}.
The 31 other routes of Fail2Drive use assets that are missing from one of the two versions.
Each route runs on both versions on the same GPU, with the same seed.

Neither policy collapses (\autoref{tab:simversion}).
TFv6 scores the same on Fail2Drive and nearly the same on Bench2Drive.
SimLingo, which sees the scene through a single camera, loses 7 to 10 points of driving score and 15 to 17 points of success rate.
Its largest drop is on the 34 Bench2Drive routes at night with fog, which Unreal Engine~5 renders much darker: $-17.0$ points of driving score.
On the other routes of Bench2Drive, it loses 5.0 points.
These drops are much smaller than the gap to \ours, where TFv6 succeeds in only 5.3\% of the scenarios and SimLingo in 6.7\% (\autoref{tab:results}).
The difficulty of \ours therefore comes mainly from its scenarios rather than from the simulator version, although part of the failures of SimLingo may come from the renderer.

\end{document}